\documentclass[conference]{IEEEtran}
\IEEEoverridecommandlockouts
\usepackage{amsmath,amssymb,amsfonts}
\usepackage{algorithmic}
\usepackage{graphicx}
\usepackage{textcomp}
\usepackage{xcolor}
\usepackage{comment}
\usepackage{tabularx}
\usepackage{tikz}
\newcolumntype{C}{>{\centering\arraybackslash}X}
\usepackage{pifont}
\newcommand{\cmark}{\ding{51}}  
\newcommand{\xmark}{\ding{55}}  
\usepackage{hyperref}
\usepackage[style=ieee]{biblatex}
\usepackage{booktabs}
\usepackage[printonlyused]{acronym}
\acrodef{iebcs}[IEBCS]{ICNS Event Based Camera Simulator}

\def\BibTeX{{\rm B\kern-.05em{\sc i\kern-.025em b}\kern-.08em
    T\kern-.1667em\lower.7ex\hbox{E}\kern-.125emX}}
\begin{document}

\title{Talk to look: Modulating spiking-based visual attention through keyword spotting on FPGA}


\setlength{\textfloatsep}{8pt plus 2pt minus 2pt}  
\setlength{\floatsep}{6pt plus 2pt minus 2pt}      
\setlength{\intextsep}{6pt plus 2pt minus 2pt}     
\setlength{\dbltextfloatsep}{8pt plus 2pt minus 2pt} 
\setlength{\abovecaptionskip}{3pt}
\setlength{\belowcaptionskip}{0pt}


\author{
\IEEEauthorblockN{Rayane Rocha\textsuperscript{1,2,4},
Paolo Ritirato\textsuperscript{2},
Piotr Wzorek\textsuperscript{3},
Tomasz Kryjak\textsuperscript{3},
Karla Štěpánová\textsuperscript{4} and
Giulia D'Angelo\textsuperscript{2}%
\thanks{rrrds@academico.ufpb.br, ritirpao@fel.cvut.cz, pwzorek@agh.edu.pl, tomasz.kryjak@agh.edu.pl, karla.stepanova@cvut.cz, giulia.dangelo@fel.cvut.cz}}
\IEEEauthorblockA{\textsuperscript{1}\textit{Center for Applied Sciences and Education, Federal University of Paraíba, João Pessoa, Brazil}\\
\textsuperscript{2}\textit{Dept. of Cybernetics, Faculty of Electrical Engineering, Czech Technical University in Prague, Czech Republic}\\
\textsuperscript{3}\textit{Embedded Perception and Autonomous Systems Group, AGH University of Krakow, Poland}\\
\textsuperscript{4}\textit{Czech Institute of Informatics, Robotics and Cybernetics, Czech Technical University in Prague, Czech Republic}}
}

\maketitle

\begin{abstract}
Selective visual attention allows biological systems to process only behaviorally relevant regions of a scene, combining stimulus-driven saliency with goal-directed control. Spiking models of visual attention based on perceptual grouping compute stimulus-driven saliency efficiently from event-based data, but have so far remained purely bottom-up. 
We present a bio-inspired system in which spoken directional keywords steer spiking-based visual attention. Keywords are recognized from the events of a neuromorphic auditory sensor by a graph neural network on an FPGA, with an end-to-end latency of 62~\textmu s and an estimated power consumption below 0.5~W. The network is trained on \textit{SpeechEnergy}, our voice-range spiking version of the Google Speech Commands dataset, which reduces the event rate by 77\%. Following principles of human attention, each direction word shifts attention towards the indicated side until it lands on an object, without prior knowledge of its location, and the object is then maintained by a multiplicative attention field. The system was evaluated on simulated, monitor-recorded and real-world event data, with written, recorded and live spoken commands. With written commands and without clutter, attention reached the nearest object in the commanded direction in 98.4--100\% of steps (90.7\% in cluttered real scenes). With keywords recognized by the FPGA, it reached the instructed object in 74.7--83.6\% of steps without clutter, and still settled on an object in nearly every step. These results demonstrate a compact, efficient bio-inspired system that brings top-down, language-driven guidance to visual attention for robotic systems.
\end{abstract}

\begin{IEEEkeywords}
event-based sensing / computing, spiking neural networks, visual attention, keyword spotting, language cueing
\end{IEEEkeywords}

\section{Introduction}\label{sec:intro}
Robots acting in the real world must interpret visual input onboard under tight latency and energy constraints. Yet most current pipelines rely on deep learning models that process every pixel of every frame uniformly, wasting computation on redundant, task-irrelevant information~\cite{gallego2022event}. Mammals handle the same task through selective visual attention~\cite{rizzolatti1983mechanisms}, which prioritizes behaviorally relevant regions of a scene as these compete for limited neural resources~\cite{desimone1995neural}. This selection results from the interaction of bottom-up mechanisms, driven by scene stimuli, and top-down mechanisms, guided by the observer's goals~\cite{corbetta2002control}. 

Bio-inspired artificial attention models adopt the same principle to lower computational load~\cite{borji2013state}, but they are either purely bottom-up, selecting regions by stimulus saliency alone~\cite{itti2001computational,itti1998model}, or rely on top-down guidance that is fixed before operation, such as the features of a predefined search target~\cite{NAVALPAKKAM2005205}, and may therefore diverge from the user's current intent. In biological systems, instead, attention is continuously shaped by other sensory modalities~\cite{meredith1986visual} to build a coherent representation of the environment and guide action~\cite{knudsen2007fundamental}. 

Language, in particular, guides attention through its semantic content~\cite{huettig2012mechanisms} and would allow the user to specify during operation which parts of the scene are relevant. This influence has been studied extensively with the visual world paradigm, in which participants' eye movements are recorded while they listen to utterances referring to a visual scene~\cite{tanenhaus1995integration,huettig2011looking}, where fixations to a named object begin to increase about 200~ms after its name is spoken~\cite{allopenna1998tracking}. Language and vision are thus integrated incrementally, as speech unfolds, and even isolated direction words such as ``left'' and ``right'' shift attention toward the indicated side, despite not predicting the target location~\cite{hommel2001symbolic}.

\begin{figure}[!t]
\centering
\includegraphics[width=1\linewidth]{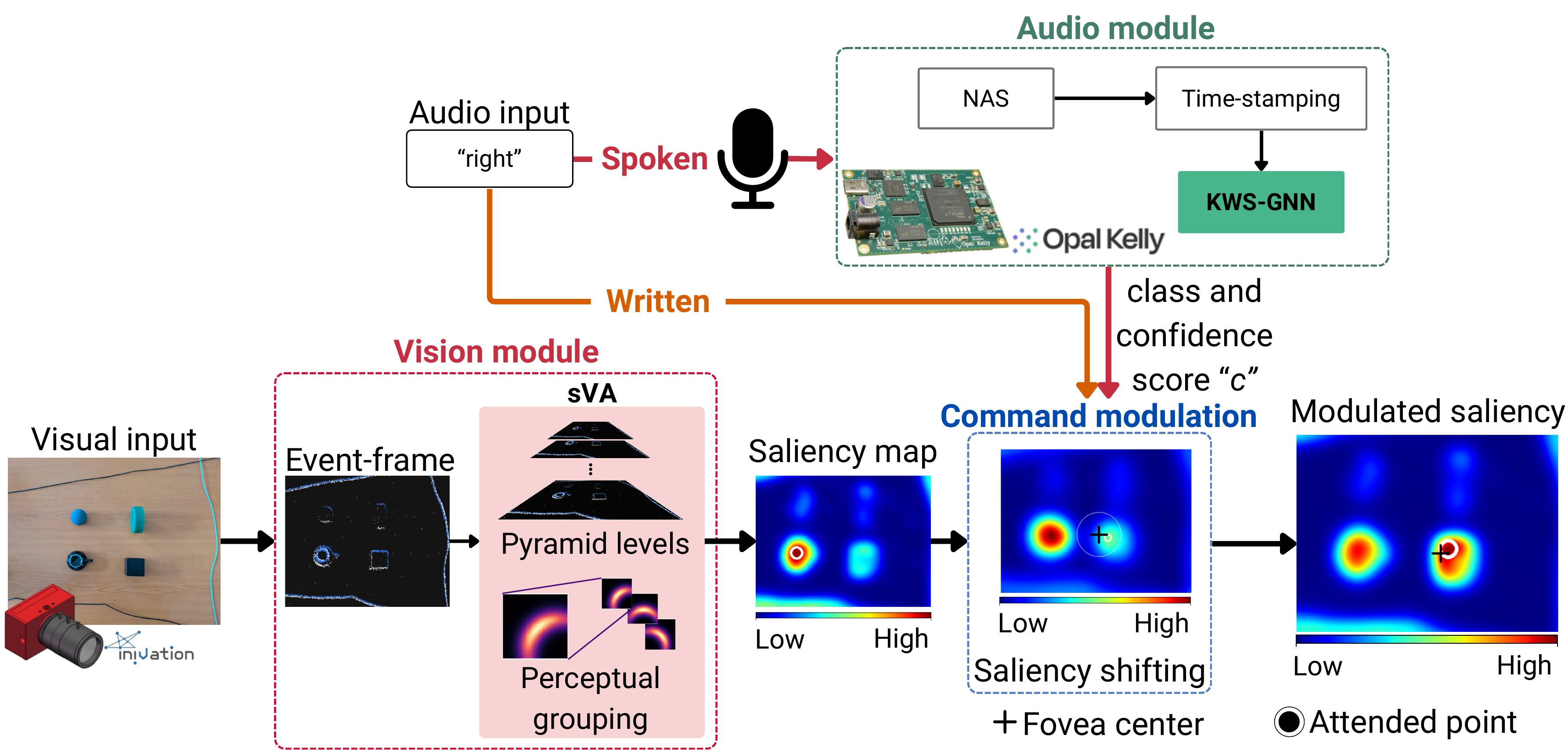}
\caption{\textbf{Talk to look architecture overview:} From left to right, events input from the DAVIS346 camera are fed into the Vision module (red) outputting a saliency map (from 0, blue, to 1, red) of the visual field. In parallel, the audio signal is fed into the Audio module (green) through a neuromorphic auditory sensor (NAS) on the FPGA, converted into events, which the keyword spotter KWS-GNN classifies into directional keywords and sends to the Command modulation module. The command modulation (blue) combines the two streams to shift the fovea (black cross) toward the commanded direction (saliency shifting) through saliency modulation until the fovea captures the new object. The output of the system is the attended location (white circle), the most salient point in the new object location.}
\label{fig:system}
\end{figure}

However, the integration of vision and language on robots is limited by computational cost in both modalities~\cite{zhong2025survey}. Sensory data are often processed densely at fixed rates~\cite{gallego2022event}, and both streams are typically processed by computationally demanding deep learning models~\cite{strubell2019energy,liu2024grounding}.
Neuromorphic sensors address dense, fixed-rate processing by responding only to changes in the light or acoustic signal, producing sparse, asynchronous data streams. Event-based cameras, descended from early silicon retinas~\cite{mead1988silicon}, encode per-pixel brightness changes as events $(x, y, t, p)$, where $p$ is the polarity of the change, with microsecond temporal resolution and milliwatt-level power consumption, so that static scene regions generate no data~\cite{gallego2022event}. A similar approach has been applied to auditory sensing. In audition, the cochlea analyzes each frequency at a different position along the basilar membrane (place principle)~\cite{helmholtz1863lehre}. Lyon and Mead first implemented this principle in silicon as an analog circuit with continuous outputs~\cite{lyon1988analog}, while later spiking silicon cochleae, such as the Dynamic Audio Sensor (DAS)~\cite{liu2013asynchronous}, encode sound as asynchronous, frequency-specific spike streams. Unlike these custom chips, the Neuromorphic Auditory Sensor (NAS)~\cite{jimenez2017binaural} is an open-source FPGA design~\cite{gutierrez2021opennas}, allowing processing algorithms to be integrated on the same device.

Recent bio-inspired event-based attention models exploit data sparsity to locate salient regions from motion~\cite{d2020event} or through perceptual grouping~\cite{iacono2019proto,ghosh2022event}. Spiking implementations on neuromorphic hardware further reduce latency to $\sim$16~ms~\cite{d2022event} and power consumption to 0.3~mW~\cite{liskova2026neuromorphic}, enabling closed-loop autonomous exploration~\cite{dangelo2025wandering} and sign language recognition~\cite{liskova2026neuromorphic}. However, none of these models can be steered by language during operation, nor do they integrate a neuromorphic auditory pathway. 

This work closes this gap by building an architecture that pairs bio-inspired models with neuromorphic sensing and event-driven computation in both modalities (Figure~\ref{fig:system}). Building on the spiking proto-object system of D'Angelo et al.~\cite{dangelo2025wandering}, which autonomously explores the scene through visual attention alone, we add a top-down auditory pathway with minimal directional keywords (left, right, up, and down) to steer the focus of attention over the bottom-up saliency map toward the instructed region. Keywords are detected by an end-to-end FPGA system~\cite{matykiewicz2026endtoend} that couples a Neuromorphic Auditory Sensor~\cite{jimenez2017binaural} with a graph neural network~\cite{jeziorek2026hardware} for low-power, low-latency processing. Stimulus-driven saliency and goal-directed control are thus merged within a single efficient attention mechanism for robotic systems.

The main contributions of this work are as follows:

\begin{itemize}
 \item A modulation grounded in human attention~\cite{hommel2001symbolic,stoll2015overt,reynolds2009normalization}, through which spoken directional keywords steer a bottom-up, spiking proto-object model~\cite{dangelo2025wandering} during operation, without prior knowledge of object locations.
 \item To our knowledge, the first system coupling spiking visual attention~\cite{dangelo2025wandering} with an FPGA keyword spotter~\cite{matykiewicz2026endtoend,jeziorek2026hardware} that processes the events of a neuromorphic auditory sensor~\cite{jimenez2017binaural}, with an end-to-end latency of 62~\textmu s and an estimated power of 0.483~W.
  \item A voice-range spiking version of the Google Speech Commands dataset~\cite{speechcommandsv2}, released openly, that reduces the event rate by 77\% while improving keyword spotting accuracy.
  \item An evaluation on simulated, monitor-recorded and real-world event data, with and without clutter, including a real-world demonstrator with live speech, using two metrics derived from eye-tracking research~\cite{huettig2011using,nuthmann2010object}.
\end{itemize}

\section{Related work}
\label{sec:realted}

Integrating vision and language within a single system has been the focus of numerous studies. For written language, most current computational approaches rely on deep learning models, ranging from open-set detectors conditioned on referring expressions~\cite{liu2024grounding}, through multimodal Variational Autoencoders (VAEs)~\cite{sejnova2024bridging}, to vision-language-action models~\cite{zhong2025survey}. Vision has also been combined with auditory information, including both non-linguistic sounds and spoken language. In~\cite{arandjelovic2018objects}, the audio signal is used to localize the sound-generating object in an image. Similarly, in~\cite{harwath2018jointly}, a spoken description of an image is used to highlight the regions referred to by individual words. Finally, ~\cite{tsiami2020stavis} proposed STAViS, a model trained to predict human eye fixations in videos based on both visual and auditory information.

Event-based sensors avoid such dense processing, but exploiting their sparsity requires algorithms that process events continuously. Examples include graph neural networks (GNNs)~\cite{schaefer2022aegnn}, which represent the event stream as a graph, and spiking neural networks (SNNs)~\cite{voudaskas2025spiking}, which process events directly without any intermediate representation. These real-time, low-power operations further require specialized hardware to run efficiently. SNNs are executed on neuromorphic platforms such as SpiNNaker~\cite{furber2014spinnaker} or Speck~\cite{yao2024spike}, where information is represented and processed as events in time~\cite{roy2019towards}, while sparsity-aware GNN inference is enabled by custom FPGA architectures~\cite{jeziorek2026embedded,yang2024evgnn}.

With bio-inspired sensors available for both visual and auditory modalities, several works have combined them. Chan et al.~\cite{chan2012neuromorphic} mounted a pair of silicon cochleae and a silicon retina on a robot that learns to localize sound sources through visual feedback, and O'Connor et al.~\cite{oconnor2013realtime} added input from a silicon cochlea to a network that classifies digits from a silicon retina. Event-based vision has also been paired with language, but as text rather than speech, through multimodal large language models~\cite{liu2025eventgpt} and large corpora of annotated referring expressions~\cite{kong2025talk2event}.

None of these works, however, relies on bio-inspired visual attention mechanisms such as proto-object models~\cite{walther2006modeling}, which perceptually group visual information into candidate objects without training. Consistent with human gaze being guided by objects rather than low-level features~\cite{stoll2015overt}, they restrict further processing to a few relevant regions of the scene. Proto-object models emulating the border-ownership selectivity of neurons in the secondary visual cortex (V2)~\cite{zhou2000coding} have also become progressively more efficient. Originally frame-based~\cite{russell2014model}, they were adapted to event-based cameras, exploiting the sparsity of event data to locate salient regions from intensity~\cite{iacono2019proto} or disparity~\cite{ghosh2022event}, but still running on conventional CPU/GPU architectures, with latencies of 100~ms and 170~ms, respectively. Matching this sparse input with equally sparse, event-driven computation further reduces power and latency, as shown by a spiking proto-object model on SpiNNaker~\cite{d2022event}, which lowers latency to 16~ms, and its closed-loop extension for autonomous exploration~\cite{dangelo2025wandering} adds spiking object-motion sensitivity, which discards 85\% of the input events. All these proto-object models, however, remain purely bottom-up. A top-down bias has been introduced only in a non-proto-object, event-driven saliency model sparsely computed from event density on an FPGA~\cite{asgari2022fpga}, where the bias is fixed before operation and derived from vision alone. Thus, although efficient, neither the FPGA saliency system nor the proto-object attention models can be steered by language during operation, and neither integrates a neuromorphic auditory pathway. This work addresses this gap by bringing task-driven guidance into a bio-inspired multimodal framework for future robotic systems.

\section{Proposed method}
\label{sec:method}

The proposed system consists of three modules (Figure~\ref{fig:system}). The visual module is a spiking-based visual attention model (sVA) that computes the saliency of the scene from event data (Section~\ref{sec:attention}). The audio module is a keyword spotter (KWS) that recognizes spoken commands from the raw auditory signal (Section~\ref{sec:kws}). The spatial command modulation module connects the two and shifts the focus of attention in the direction indicated by each keyword (Section~\ref{sec:modulation}).

\subsection{Vision module: spiking visual attention (sVA)}
\label{sec:attention}

In this work, the saliency map is generated by perceptually grouping visual information by the spiking proto-object model proposed in~\cite{dangelo2025wandering}. Proto-objects are salient parts of the scene that could potentially contain an object perceptually grouping the information in the scene. The sVA model detects them with arc-shaped kernels of different orientations, known as von Mises filters (see Eq.~\ref{eq:vm}), and combines their responses into a final saliency map of the field of view.
Events captured by the event-based camera are accumulated in non-overlapping 100~ms time windows to build a reliable saliency map, consistent with biological evidence showing that the visual system integrates information over a window of approximately 100~ms before committing to a saccadic decision~\cite{ludwig2005temporal}. The collected events are converted into a binary event-frame, where any pixel that produced an event is set to 1, regardless of polarity.
The event-frame is built at half the camera resolution (173 $\times$ 130 px instead of 346 $\times$ 260 px) to spatially pool the information further decreasing computational loads. To join scattered events into continuous contours, the event-frame is spatially smoothed by downsampling it by a factor of 6 and upsampling it back to its original size. This merges neighboring events into connected regions.
The proto-objects are detected with eight von Mises kernels~\cite{dangelo2025wandering} (stride 1 and no padding), one per orientation $\theta \in \{0, \pi/4, \dots, 7\pi/4\}$,
\begin{equation}\label{eq:vm}
  VM_\theta(x, y) = \frac{\exp\!\left(\rho \cdot R_0 \cdot \cos\!\left(\tan^{-1}(-y, x) - \theta\right)\right)}
                         {I_0\!\left(\sqrt{x^2 + y^2 - R_0}\right)}
\end{equation}
\noindent where $(x, y)$ are coordinates relative to the kernel center, $R_0$ is the radius of the arc, $\rho$ its concentration, $\tan^{-1}(-y, x)$ the two-argument arctangent, and $I_0$ the modified Bessel function of the first kind of order zero (see Table~\ref{tab:attention_params} for the full list of parameters). The eight filter responses drive a layer of leaky integrate-and-fire (LIF) neurons, one per pixel, implemented with sinabs 3.1.3 (SynSense). The spikes of all orientations are summed and normalized to 8-bit integer values. The resulting frame is the saliency map $S_k$ of the $k$-th window. The maximum value in the saliency map constitutes the most salient point in the scene (see Figure~\ref{fig:system}). As this work focuses on audio-visual integration, the sVA runs on a CPU, although its spiking implementation can be deployed on neuromorphic hardware~\cite{d2022event}.

\begin{table}[t]
\centering
\caption{Parameters of the spiking visual attention model.}
\label{tab:attention_params}
\small
\begin{tabular}{@{}ll@{}}
\toprule
Parameter & Value \\
\midrule
\multicolumn{2}{@{}l}{\emph{Pre-processing}} \\
Time window $\Delta t$ & 100 ms \\
\midrule
\multicolumn{2}{@{}l}{\emph{Von Mises kernels}} \\
Orientations $\theta$ & 8, in steps of $\pi/4$ \\
Kernel size & 16 px \\
Arc radius $R_0$ & 8 px \\
Arc concentration $\rho$ & 0.015 \\
Convolution stride & 1 px \\
\midrule
\multicolumn{2}{@{}l}{\emph{LIF neurons}} \\
Membrane time constant $\tau_{\mathrm{mem}}$ & 0.3 \\
\bottomrule
\end{tabular}
\end{table}

\subsection{Audio module: neuromorphic audio sensor \& keyword spotter on FPGA}
\label{sec:kws}

The second module includes a keyword spotting system employing a Neuromorphic Auditory Sensor (NAS) to convert acoustic activity directly into a sparse spike stream. 
The NAS processes audio through a bank of frequency-selective channels and generates events in response to acoustic activity detected in individual frequency bands. 
Each event is represented as \(e_i = (t_i, ch_i)\), where \(t_i\) denotes the event timestamp in milliseconds, and \(ch_i\) identifies the frequency channel in which the event was generated. This representation enables asynchronous operation, in which each event can be processed as soon as it becomes available, without waiting for a complete audio frame to be accumulated. To exploit this property, we employ the event-by-event graph neural network (GNN) architecture proposed in~\cite{jeziorek2026hardware}, which we refer to as keyword-spotter GNN (KWS-GNN). Each incoming event is incorporated into a dynamically updated graph, where directed edges connect it to previously observed events. By restricting message passing to edges directed from earlier to later events, the graph preserves temporal causality. This causal graph construction enables event-by-event inference without requiring the complete input sequence to be available in advance. Each event, together with its neighborhood, is processed by a sequence of \textit{PointNetConv}~\cite{POINTNET} graph convolution layers, which combine features from events connected by edges.

The features extracted by the graph convolution layers are pooled over predefined time windows (10 ms). The resulting pooled features are then processed by the network head, which incorporates a gated recurrent unit (GRU) to capture temporal dependencies over longer contexts. The network produces two outputs: \textit{classification scores} for each target keyword and a \textit{confidence score} used for end-of-word detection.

To fully exploit the temporal and frequency-domain sparsity of the input data, the KWS-GNN was implemented as a custom hardware architecture and deployed on an FPGA (Artix-7, Opal Kelly XEM7310). Combined with the NAS and the LIF-based filtering modules on the same device~\cite{matykiewicz2026endtoend}, the FPGA implementation forms an end-to-end system that performs keyword spotting directly from raw audio processed as a stream of events. The resulting system offers low latency and power consumption, while its parameterized and flexible hardware architecture can be adapted to the requirements of different tasks.
The FPGA outputs predictions every 10~ms, each containing a confidence value and one score per class, all decoded as 8-bit integers. These predictions are sent on the PC, which runs the sVA model, through the Opal Kelly FrontPanel Python API. There, they are grouped into batches of 25, that is, 250~ms of audio, and each batch yields at most one keyword, the class with the highest average score.

For the purpose of this work, we introduced several modifications to the KWS system proposed in~\cite{matykiewicz2026endtoend}. First, we limited the vocabulary to four directional keywords: \textit{up}, \textit{down}, \textit{left}, and \textit{right}. The network, therefore, outputs five classification scores: one for each keyword and one for the \textit{unknown} class. The model was trained on the spiking version of the Google Speech Commands Dataset v2 (GSCDv2)~\cite{speechcommandsv2}, released as open source by the authors of~\cite{matykiewicz2026endtoend}. The event data in this dataset were generated with a 32-channel NAS tuned to the range of human hearing (20~Hz to 22~kHz).

Because its high-frequency channels carried a large amount of noise, a new dataset, \textit{SpeechEnergy}, was generated by converting GSCDv2 into spikes with a 32-channel NAS tuned to the frequency range that contains most of the energy of speech (20~Hz to 2.1~kHz)~\cite{byrne1994international}. 

This reduced the average event rate by 77\% and the median rate by 90\% (see Table~\ref{tb:speechenergy}), which lowers the processing load and power consumption. The reduction comes mainly from removing the background noise present even during silence. The highest event rates, which occur during speech, decreased by only 25\% at the 99th percentile, suggesting that the information carried by the spoken keyword was preserved. With this noise already reduced by the NAS, the LIF-based filtering was removed. The less noisy \textit{SpeechEnergy} dataset yielded a higher keyword spotting accuracy: 91.44\% compared with 90.38\% for the original frequency range (measured on the test set after 50 training epochs, 5 calibration epochs, and 8 bit weights and activations quantization).

The final hardware design used for this work was implemented on the Opal Kelly XEM7310 FPGA (with 100 MHz clock for KWS-GNN, and 48~MHz for NAS) without any timing violations. We report its utilization at 100940 LUT, 90616 FF, 59.5 BRAM and 74 DSP with an end-to-end latency (including both the sensor and the network) measured at a maximum of 62 \textmu s. The average power consumption was estimated at 0.483~W (based on toggle rates obtained through post-implementation simulation on a representative input sample).

\begin{table}[t]
\centering
\caption{Comparison of the original spiking GSCDv2 dataset~\cite{matykiewicz2026endtoend} and the \textit{SpeechEnergy} dataset.}
\small
\setlength{\tabcolsep}{4pt}
\begin{tabular}{@{}lccc@{}}
\toprule
 & GSCDv2~\cite{matykiewicz2026endtoend} & \textit{SpeechEnergy} & $\Delta$ \\
\midrule
NAS frequency range & 20~Hz -- 22~kHz & 20~Hz -- 2.1~kHz &  \\
Mean event rate (ev/s) & 35.2k & \textbf{8.1k} & $-77\%$ \\
Median event rate (ev/s) & 30k & \textbf{3k} & $-90\%$ \\
KWS accuracy (\%) & 90.38 & \textbf{91.44} & \\
\bottomrule
\end{tabular}\label{tb:speechenergy}
\end{table}

\subsection{Command modulation module}
\label{sec:modulation}

The main contribution of this work is the integration of the sVA and the KWS through a modulation that introduces a task into visual attention. Each verbal command is converted into a spatial bias on the saliency map, so that attention shifts towards the proto-object in the commanded direction. In this way, top-down control is brought, for the first time, into a spiking proto-object model of bottom-up saliency. 
The design of the top-down module is based on three observations. First, direction words act as symbolic cues that shift attention to the indicated side~\cite{hommel2001symbolic}. A command therefore specifies the direction of the shift instead of a target. Second, attention tends to select proto-objects rather than arbitrary locations~\cite{stoll2015overt}. The shift consequently terminates when the attended region reaches a distinct saliency peak inside a proto-object. 
Third, the attended object must keep attention retaining an advantage over competing regions until a new command is issued. Following the normalization model of attention~\cite{reynolds2009normalization}, the saliency map is multiplied by an attention field, a Gaussian centered on the attended location that equals 1 far from it. Because the weighting is multiplicative, salient objects near the attended location are enhanced, while the background, having low saliency, remains low.
The modulation operates on the saliency maps $S_k(\mathbf{x}) \in [0, 255]$ produced in successive 100~ms windows, indexed by $k$, where $\mathbf{x} = (x, y)$ is a pixel of the 173 $\times$ 130~px grid, with $x$ increasing to the right and $y$ downwards.

Two quantities are carried from one window to the next. The first is the fovea $\mathbf{f}_k$, the center of the foveal region, which is the region currently attended. It is initialized at the most salient pixel of the first window and is moved only by commands. The second is the membrane map $M_k$, a running average of recent saliency maps that prevents a single noisy window from displacing attention. Named after the membrane potential of a LIF neuron, it integrates its input pixel-wise, with a leak. 
Initialized to zero, the membrane is updated at every window as:
\begin{equation}
  M_k(\mathbf{x}) = \lambda M_{k-1}(\mathbf{x}) + (1-\lambda)\, S_k(\mathbf{x}) \left[1 + \beta\, G_k(\mathbf{x})\right],
  \label{eq:membrane}
\end{equation}
\noindent where the retention factor $\lambda$ is the fraction of the previous membrane value kept at each window, and the foveal gain $\beta$ sets the strength of the bias. With $\lambda = 0.5$, the weight of each window is halved at every subsequent window, so that the membrane reflects mainly the last few hundred milliseconds. Since the weights $\lambda$ and $1-\lambda$ sum to one, $M_k$ is an average rather than a sum. These values have been kept fixed across all experiments, without tuning to individual conditions.

The bracket in Eq.~\eqref{eq:membrane} implements the multiplicative weight of the third observation, with $G_k$ a Gaussian centered on the fovea of the previous window,

\begin{equation}
  G_k(\mathbf{x}) = \exp\!\left(-\frac{\lVert \mathbf{x} - \mathbf{f}_{k-1} \rVert^2}{2R^2}\right),
  \label{eq:gaussian}
\end{equation}

\noindent where $\lVert \mathbf{x} - \mathbf{f}_{k-1} \rVert$ is the Euclidean distance in pixels between $\mathbf{x}$ and the fovea, and $R$ is the foveal radius. $G_k$ equals 1 at the fovea and decays toward 0 with distance. With $\beta = 2$, saliency at the fovea is therefore multiplied by $1 + \beta = 3$, while saliency far from it is multiplied by approximately 1 and left unchanged. As a result, the foveal region accumulates a higher membrane value than competing regions and keeps this advantage until a command displaces the fovea.

Each command is processed in four steps: it is first accepted, then shifts the fovea in the commanded direction, which determines the attended location, until the fovea is captured by an object.

\textit{Command acceptance:} The KWS reports at most one keyword per 250~ms, the one with the highest score (Section~\ref{sec:kws}). This keyword is accepted as a command if its confidence $c$ reaches the threshold $c_{\min}$. Predictions of the ``unknown'' class are discarded.

\textit{Fovea shift:} Each accepted command is converted into an angle $\psi$, measured from the $x$ axis towards the $y$ axis: $\psi = 0$ for ``right'', $\pi/2$ for ``down'', $\pi$ for ``left'' and $3\pi/2$ for ``up''. The fovea then moves $d$ pixels per window along this angle, $\mathbf{f}_k = \mathbf{f}_{k-1} + d\,(\cos\psi, \sin\psi)$, and stops at the frame border. Without a command, it remains in place.

\textit{Attended location:} The attended location $\mathbf{a}_k$ is the pixel of maximum membrane value within distance $R$ of the fovea, so that it falls on an object whenever one lies inside this region. It is the output of the system and the quantity scored in the experiments.

\textit{Capture:} The shift ends when the fovea is captured by an object. Capture requires two criteria. First, the fovea must have traveled at least $d_{\min}$ pixels since the command, so that it is not recaptured by the object it is leaving. Second, the membrane at $\mathbf{a}_k$ must be at least $\gamma$ times its mean over the foveal region, which indicates a distinct peak produced by an object rather than a uniformly salient patch. Upon capture, the fovea moves to $\mathbf{a}_k$ and remains there until the next command.

The parameter values, chosen empirically to obtain a smooth shift and a stable capture, and kept fixed across all experiments, are listed in Table~\ref{tab:params}, with distances in pixels of the processing grid.
 
\begin{table}[htbp]
\centering
\caption{Parameters of the command modulation.}
\label{tab:params}
\small
\begin{tabular}{@{}llp{0.55\columnwidth}@{}}
\hline
Parameter & Value & Definition \\
\hline
$\lambda$ & 0.5 & membrane retention factor \\
$\beta$ & 2 & foveal gain \\
$R$ & 25 px & foveal radius (Gaussian width and readout radius) \\
$c_{\min}$ & 0.6 & confidence threshold \\
$d$ & 8 px & pan step per window \\
$d_{\min}$ & 50 px & minimum travel before capture \\
$\gamma$ & 1.5 & capture ratio \\
\hline
\end{tabular}
\end{table}

\newcommand{\zoompair}[8]{%
\begin{tikzpicture}[baseline=(s.south)]
  \node[anchor=south west, inner sep=0] (s) at (0,0) {\includegraphics[height=3.0cm]{#1}};
  \begin{scope}[x={(s.south east)}, y={(s.north west)}]
    \draw[red, thick] (#3,#4) rectangle (#5,#6);
    \coordinate (zt) at (#5,#6);
    \coordinate (zb) at (#5,#4);
  \end{scope}
  \node[anchor=west, inner sep=0, draw=red, thick] (t) at ([xshift=0.7cm]s.east) {\includegraphics[height=2.2cm]{#2}};
  \draw[red, thin] (zt) -- (t.north west);
  \draw[red, thin] (zb) -- (t.south west);
  \node[below=3pt] at (s.south) {\small #7};
  \node[below=3pt] at (s.south -| t.south) {\small #8};
\end{tikzpicture}}

\begin{figure*}[t]
\centering
\zoompair{figures/synthetic_setup.jpg}{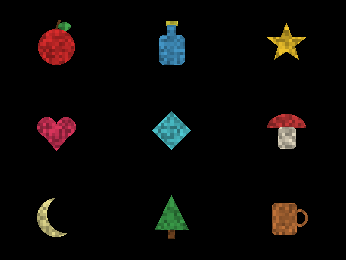}{0.522}{0.813}{0.649}{0.952}{(a) Monitor setup}{(b) Synthetic stimulus}%
\hfill
\zoompair{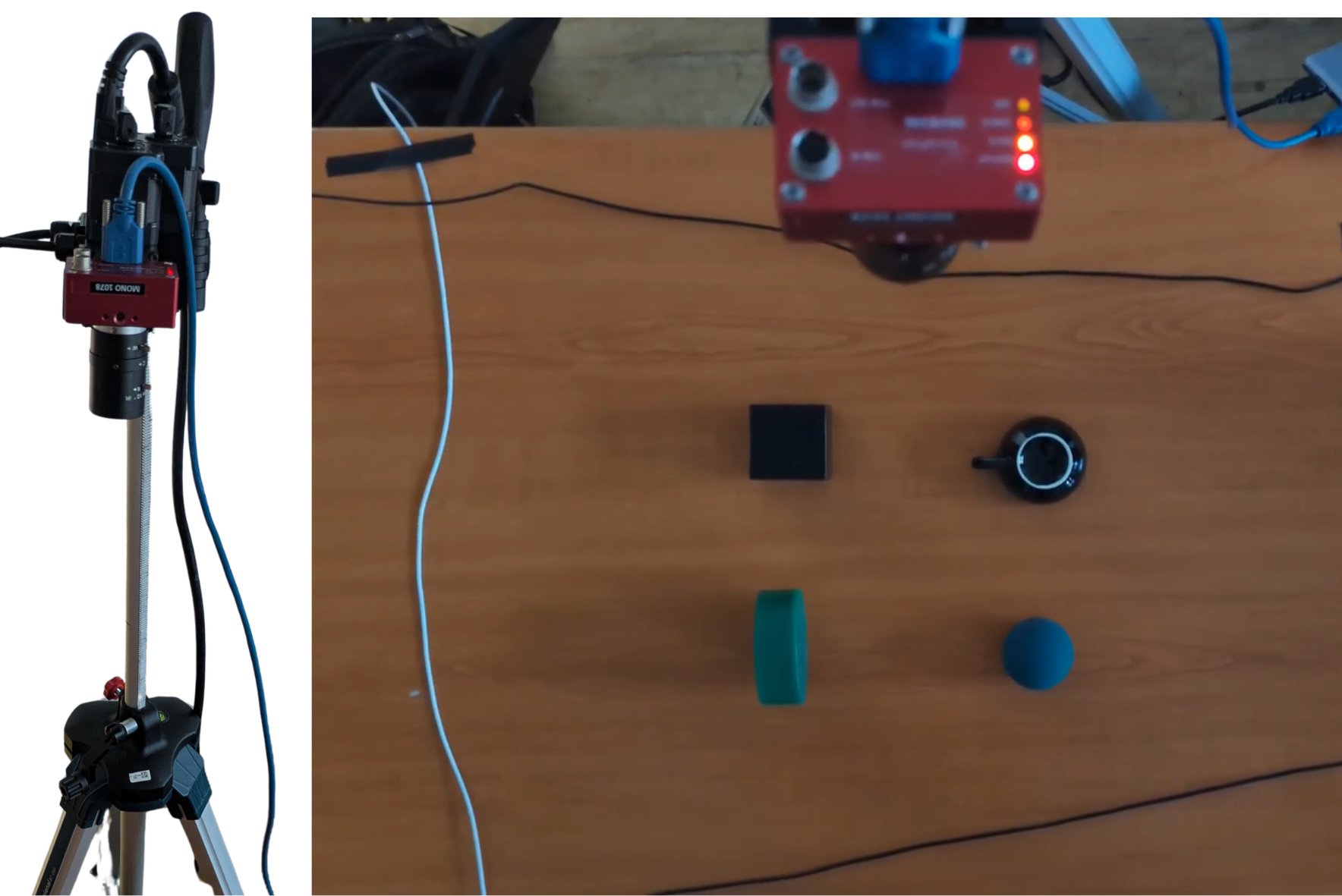}{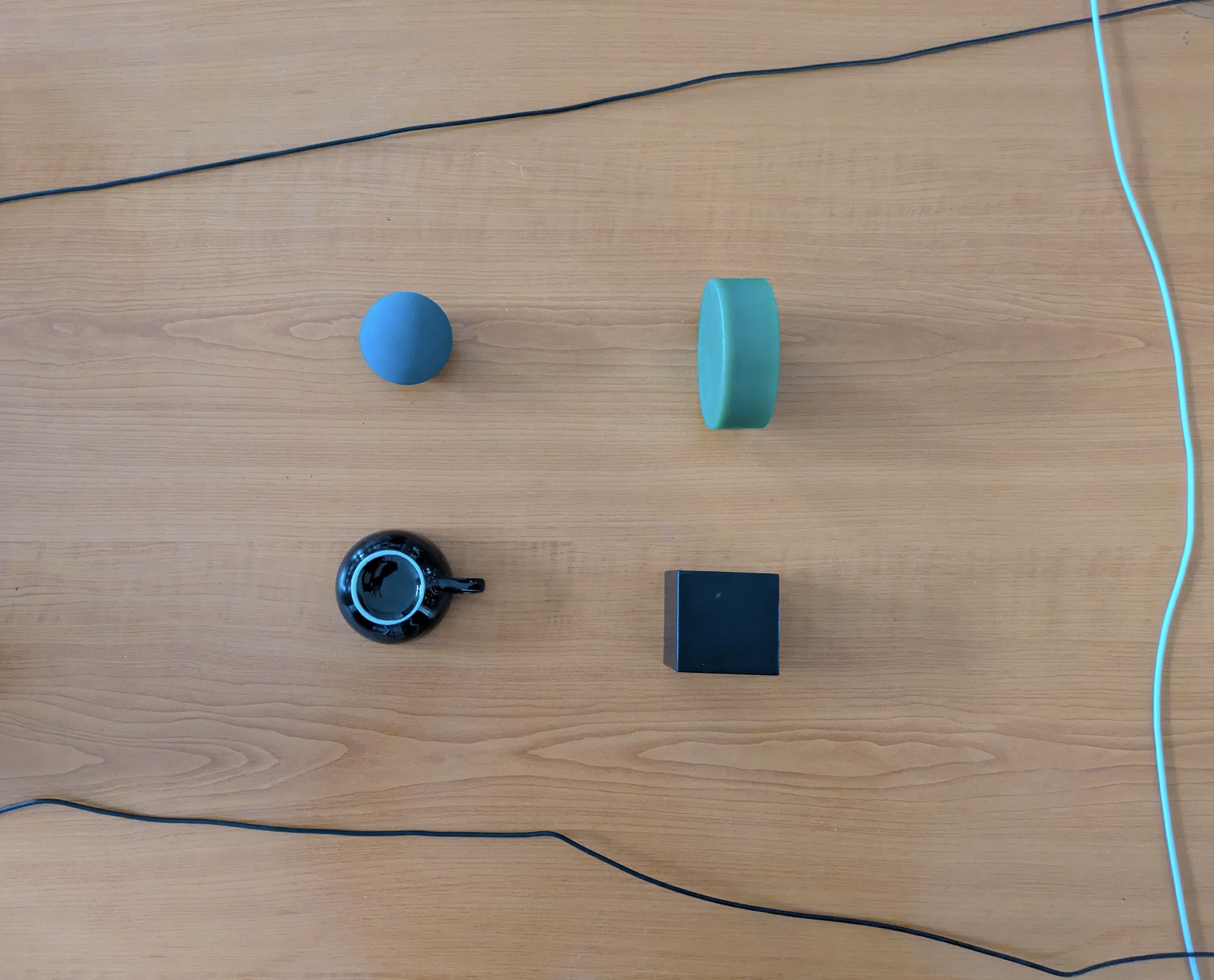}{0.456}{0.083}{0.973}{0.659}{(c) Real-world setup}{(d) Real-world objects}
\caption{Experimental setups and stimuli. (a) Monitor setup: the DAVIS346 records the synthetic videos played on the monitor, the microphone feeds spoken commands to the FPGA board through the audio jack, and the FPGA sends the keyword predictions to the PC over the FrontPanel USB connection. (b) Example of a synthetic stimulus: nine distinct colored shapes with speckle texture on a black background, without clutter. (c) Real-world setup: the DAVIS346 camera on the FLIR PTU.  (d) Real-world objects (cup, ball, cylinder and cube) in the 2 $\times$ 2 layout, in the scene with cable clutter.}
\label{fig:setups}
\end{figure*}

 \providecommand{\todo}[1]{\textcolor{red}{[#1]}}

\section{Experiments and Results}
\label{sec:exp}
In order to evaluate the proposed system (described in Section~\ref{sec:method}), a number of experiments have been performed using both synthetic and recorded data.
The tests described below aim to answer the following questions: (1) Does the modulation steer attention when the command is known? (2) Does the modulation still steer attention when the scene contains background clutter, and when the events are recorded with a real event camera instead of being simulated? (3) How does the prediction accuracy of the keyword spotting module affect the results? (4) Does the system work in real-world scenarios? 


\subsection{Visual stimuli}
\label{sec:stimuli-vision}

For evaluation purposes, we used two different sources of visual stimuli: synthetic videos (converted to events with simulation tools and recorded on a monitor with the DAVIS346 sensor) and objects in a real-world setting captured by the event camera.


\paragraph{Synthetic stimuli}
\label{sec:synthetic}
To evaluate the model under controlled conditions we generated synthetic videos in Python at 346 $\times$ 260~px, matching the resolution of the DAVIS346. Each lasts 10~s (200 frames at 20 frames per second) and shows 4, 6 or 9 objects on a black background, on a centered grid (2 $\times$ 2, 3 $\times$ 2 or 3 $\times$ 3) with equal spacing. Objects are identical disks or nine distinct shapes (apple, bottle, star, heart, diamond, mushroom, moon, tree, mug), in color or as white silhouettes (mono), each within a 60 $\times$ 60~px square (55 $\times$ 55~px for 9 objects). 
Since static objects produce no events, all objects move together with a 1~px circular jitter (loosely mimicking microsaccadic motion~\cite{dangelo2025wandering}), stepping at each frame to the next of their eight neighboring positions. 

To test robustness to clutter, half of the categories add a background of 250 light-gray strokes (1~px wide, 12--55~px long, gray level 200--250), oriented at $-35^\circ$ or $20^\circ$ $\pm 8^\circ$ and blurred with a Gaussian filter ($\sigma = 1.2$~px). The background is the same in all videos and jitters coherently with the objects. Videos are encoded with H.264 in lossless mode (libx264rgb), so that each frame keeps exactly the rendered pixel values. Standard lossy compression introduces small pixel changes that vary from frame to frame. Since the event camera and the simulator respond to any brightness change, these artifacts would generate spurious events in static regions of the scene.

For the simulation-based experiments, those synthetic videos were converted to events using the ICNS Event Based Camera Simulator (IEBCS)~\cite{joubert2021event} using its default parameters. To test the model on raw events, the same videos were also played on a Dell P2425HE monitor at 60~Hz and recorded with a DAVIS346 event camera~\cite{taverni2018front} under office lighting, with the video filling the camera's field of view (Fig.~\ref{fig:setups}). Events recorded with the DAVIS camera are filtered with the background-activity filter of the dv-processing library (iniVation; 500~$\mu$s time window), which removes isolated events not supported by neighboring pixels. To avoid focusing the attention on sensor noise, the first fixation is triggered only once a window contains at least 300 events and its saliency peak exceeds twice the map mean. Until the first command arrives, the fovea tracks the most salient point in each window.

\paragraph{Real-world scenario}
\label{sec:real}
For real world scenarios, four objects were used, a cup, a ball, a cylinder, and a cube, of different colors and shapes. The objects have been arranged in three layouts: two objects in a row (cube, ball), three in a row (cylinder, cube, ball), and four in a 2 $\times$ 2 grid (cup, ball, cylinder, cube). Each layout was recorded in two scenes: \textit{without clutter}, and \textit{with clutter} made of cables lying on the desk. The cables form elongated lines across the image and thus lack the closed, compact shape of a proto-object. They therefore test whether attention settles on the objects while ignoring salient but non-object structures. All recordings were made under natural daylight, avoiding artificial light sources whose flicker would generate spurious events.

The DAVIS346 was mounted on a FLIR PTU and tilted downward to face the desk (Fig.~\ref{fig:setups}c). The PTU performs small movements that emulate microsaccadic motion~\cite{dangelo2025wandering}, generating events from the static scene. Two movement patterns, the \emph{jitter} and the \emph{circular} motion, are performed at the default PTU speed of 5.9$^\circ$/s. In the \emph{jitter} movement, each target is a random pan and tilt position within $\pm 2$ PTU steps (1 step = 0.1029$^\circ$) of the center. In the \emph{circular} movement, the targets are 8 equally spaced points on a circle with a radius of 2 PTU steps. Three layouts, two scenes and two movement patterns yield 12 real-object conditions, each recorded for 30~s. These recordings undergo the same background-activity filtering as the synthetic stimuli. 

\subsection{Spoken commands}
\label{sec:commands}
To evaluate the modulation, ten spoken commands are randomly generated and issued in sequence for each scenario. Each command is constrained to be \emph{possible}, i.e., an object must lie in the commanded direction from the currently attended object; for example, ``down'' is never issued while attention is on the bottom-most object. For each visual setup, the attention modulation is first evaluated with written commands. Since these bypass speech recognition, they are always correct and are assigned a confidence of $c = 1$. The same experiments are then repeated with spoken commands predicted by the KWS-GNN. The keyword spotting module is evaluated on the \textit{SpeechEnergy} test samples, played back through the audio jack of the Opal Kelly XEM7310 FPGA board.

The predictions are retrieved from the FPGA via the Opal Kelly FrontPanel Python API and passed to the modulation module, which discards those whose confidence score falls below a threshold (Section~\ref{sec:modulation}). Before each utterance, the KWS pipeline is reset so that the recurrent state starts from zero shortly before word onset, matching the training conditions. Without such resets, the recurrent state drifts during extended silence in continuous operation, degrading recognition. 

Finally, to test the complete system under real-world conditions, the real-object scenarios are also evaluated with commands spoken live by a human into a microphone connected to the FPGA. In this setting, both modalities are fully real: the visual input comes from real objects recorded with the event camera, and the commands from live speech rather than dataset recordings.

\subsection{Procedure and scoring}
The system is evaluated by comparing, after each command, the attended location with the known positions of the objects. We first describe the experimental procedure, then how the ground-truth positions are obtained, how each command is scored, and the metrics derived from these scores.

\paragraph{Procedure}
For each of the 10 categories of synthetic stimuli (Section~\ref{sec:stimuli-vision}), 5 \textit{without clutter} and 5 \textit{with clutter}, we perform 5 trials of 10 consecutive commands (Section~\ref{sec:commands}). Each command is drawn at random with sequences being seeded per category and trial, which makes every trial reproducible.
The visual input is either a \textit{simulated} event stream (IEBCS) or the events \textit{recorded} with a DAVIS346 camera pointed at a monitor displaying the same stimuli. The commands are either \textit{written}
(typed, ground truth) or \textit{spoken} (classified by the KWS-GNN). This gives $2 \times 2 \times 50 = 200$ trials with 10 commands each, i.e. 2000 commands in total.

Finally, the complete system is evaluated in \textit{real-world} conditions, on real objects recorded with the DAVIS346 in 12 scenarios. Here, the commands are \textit{written}, \textit{SpeechEnergy} recordings, or \textit{spoken} live by a human into a microphone. With 5 trials of 10 commands per scenario, this gives $3 \times 12 \times 5 = 180$ trials (1800 commands).

\paragraph{Ground truth}
Each fixation is verified against ground-truth object masks. For IEBCS, the masks are provided directly by the renderer. For the DAVIS recordings, the masks are obtained by segmenting the grayscale (APS) frames, recorded from the same pixel array as the events, with SAM~2~\cite{ravi2025sam}, prompted by a single click per object. For the monitor recordings, ten APS frames are averaged before segmentation to reduce noise, while for real objects a single frame at 10~s is used. Overlapping pixels are assigned to the smaller object, and all masks are downsampled to the 173 $\times$ 130~px processing grid. Object centroids are computed from the masks.

\paragraph{Scoring}
Each trial is divided into steps, each consisting of one command and the windows that follow it, up to the next command or the end of the trial. For each step, we compare the attended location at the time of the command, $\mathbf{a}_{\mathrm{start}}$, with that at the end of the step, $\mathbf{a}_{\mathrm{end}}$.

The expected target is the nearest object in the commanded direction from $\mathbf{a}_{\mathrm{start}}$, excluding the object attention starts on. An object lies in the commanded direction if its centroid is displaced mainly along the commanded axis (e.g. to the right, with a horizontal distance larger than the vertical one).

An \textit{attended location} is assigned to an object if it lies on the object's mask or within a tolerance of $s$ pixels from it, and to the background otherwise. The tolerance accounts for the blur of the attention model (Section~\ref{sec:attention}), which spreads events slightly beyond the object border. It is set to twice the median object radius (the radius of a disk with the same area as the object), and reduced to 0.45 times the smallest gap between objects if a location could otherwise be assigned to two objects. 

\begin{table*}[t]
\centering
\caption{Results on synthetic stimuli, without (\xmark) and with (\cmark) clutter. Compliance is the mean $\pm$ standard deviation over trials.}
\label{tab:results}
\small
\begin{tabular*}{\textwidth}{@{\extracolsep{\fill}}lcccccccc@{}}
\toprule
Visual input & \multicolumn{4}{c}{IEBCS} & \multicolumn{4}{c}{DAVIS, monitor} \\
\cmidrule(lr){2-5}\cmidrule(lr){6-9}
Commands & \multicolumn{2}{c}{Written} & \multicolumn{2}{c}{\textit{SpeechEnergy}} & \multicolumn{2}{c}{Written} & \multicolumn{2}{c}{\textit{SpeechEnergy}} \\
\cmidrule(lr){2-3}\cmidrule(lr){4-5}\cmidrule(lr){6-7}\cmidrule(lr){8-9}
Clutter & \xmark & \cmark & \xmark & \cmark & \xmark & \cmark & \xmark & \cmark \\
Trials  & 25 & 25 & 25 & 25 & 25 & 25 & 25 & 25 \\
\midrule
Compliance (\%) & 100.0 $\pm$ 0.0 & 21.2 $\pm$ 16.8 & 80.0 $\pm$ 10.6 & 16.4 $\pm$ 11.3 & 98.4 $\pm$ 3.7 & 68.8 $\pm$ 20.1 & 83.6 $\pm$ 10.2 & 49.6 $\pm$ 20.7 \\
Lock rate (\%)  & 100.0 $\pm$ 0.0 & 40.4 $\pm$ 17.5 & 99.2 $\pm$ 2.7 & 36.4 $\pm$ 17.2 & 98.8 $\pm$ 3.2 & 81.6 $\pm$ 14.9 & 98.4 $\pm$ 6.1 & 74.0 $\pm$ 19.0 \\
\bottomrule
\end{tabular*}
\end{table*}

\begin{table}[t]
\centering
\caption{Command compliance (\%) on real objects, without (\xmark) and with (\cmark) clutter. Mean $\pm$ standard deviation over the 5 trials of each category.}
\label{tab:real}
\footnotesize
\setlength{\tabcolsep}{3pt}
\begin{tabular}{@{}llcccc@{}}
\toprule
Layout & Movement & Clutter & Written & \textit{SpeechEnergy} & Spoken \\
\midrule

2 in a row   & jitter   & \xmark & 100.0 $\pm$ 0.0 & 72.0 $\pm$ 11.7 & 76.0 $\pm$ 16.2 \\
             &          & \cmark & 100.0 $\pm$ 0.0 & 70.0 $\pm$ 14.1 & 82.0 $\pm$ 9.8 \\
             & circular & \xmark & 100.0 $\pm$ 0.0 & 78.0 $\pm$ 11.7 & 82.0 $\pm$ 13.3 \\
             &          & \cmark & 100.0 $\pm$ 0.0 & 68.0 $\pm$ 7.5 &  80.0 $\pm$ 11.0\\
\midrule
3 in a row   & jitter   & \xmark & 100.0 $\pm$ 0.0 & 74.0 $\pm$ 13.6 & 78.0 $\pm$ 7.5 \\
             &          & \cmark & 100.0 $\pm$ 0.0 & 78.0 $\pm$ 9.8 &  86.0 $\pm$ 10.2\\
             & circular & \xmark & 100.0 $\pm$ 0.0 & 72.0 $\pm$ 7.5 &  90.0 $\pm$ 11.0\\
             &          & \cmark & 100.0 $\pm$ 0.0 & 64.0 $\pm$ 16.2 & 82.0 $\pm$ 7.5 \\
\midrule
2 $\times$ 2 & jitter   & \xmark & 94.0 $\pm$ 4.9 & 78.0 $\pm$ 14.7 & 76.0 $\pm$ 10.2 \\
             &          & \cmark & 68.0 $\pm$ 27.1 & 54.0 $\pm$ 13.6 & 58.0 $\pm$ 23.2 \\
             & circular & \xmark & 100.0 $\pm$ 0.0 & 72.0 $\pm$ 16.0 & 80.0 $\pm$ 8.9 \\
             &          & \cmark & 76.0 $\pm$ 17.4 & 52.0 $\pm$ 13.3 & 70.0 $\pm$ 21.0 \\
\midrule
All          &          & \xmark & 99.0 $\pm$ 3.0 & 74.7 $\pm$ 13.1 & 80.3 $\pm$ 12.5 \\
             &          & \cmark & 90.7 $\pm$ 18.8 & 64.3 $\pm$ 15.6 & 76.3 $\pm$ 17.8 \\
\bottomrule
\end{tabular}
\end{table}

\paragraph{Metrics}
Following eye-tracking research on language comprehension, where fixations index visual attention~\cite{huettig2011using}, we treat the attended location as a fixation and derive two metrics:

The \emph{command compliance} corresponds to the fixations on an instructed object. It is the percentage of correct steps in a trial averaged over trials. Any action performed based on a wrong prediction of the spoken command cannot be compliant. 

The \emph{lock rate} reflects a basic property of human gaze, which lands preferentially on objects rather than on the background~\cite{nuthmann2010object}. It is the percentage of steps that end with attention on any object, and thus indicates whether attention settled on an object at all. The two metrics fail for different reasons, such as low compliance with a high lock rate, which means that attention settled on the wrong object, or an error in the direction of the shift. A low lock rate means that no clear saliency peak was formed.

\subsection{Results}
\label{sec:results}

Table~\ref{tab:results} reports compliance and lock rate on the synthetic stimuli, and Table~\ref{tab:real} reports compliance on real objects. Overall, the results show that directional keywords, recognized on the FPGA, can steer visual attention toward the instructed region, turning a purely bottom-up, stimulus-driven process into one that is also guided by top-down task demands. Below, we address in turn the four questions raised at the beginning of Section~\ref{sec:exp}.

\textit{Modulating attention with written commands:} Since written commands are always correct, these results show the behavior of the modulation independently of keyword spotting. On synthetic stimuli without clutter, attention reached the instructed object in almost all steps, with 100\% compliance on IEBCS and 98.4\% on DAVIS with monitor. This confirms, in an artificial system, what was observed in humans and discussed in Section~\ref{sec:intro}, namely that a direction word alone is sufficient to shift attention~\cite{hommel2001symbolic}, without prior knowledge of object locations. The command only biases the competition among saliency peaks along that direction, and the target emerges from this competition~\cite{desimone1995neural}.

\textit{Robustness to clutter:} Adding clutter affected the two synthetic setups very differently. On simulated events (IEBCS), compliance dropped from 100\% to 21.2\%, whereas on events recorded from the monitor (DAVIS) it decreased only from 98.4\% to 68.8\%. Clutter was therefore most disruptive on simulated data, contrary to the common expectation that recorded data are more challenging. The lock rate shows where this difference originates. On IEBCS, attention ended on an object in only 40.4\% of steps, against 81.6\% on DAVIS. Since the same model and stimuli were used in both cases, this points to the input rather than to the model. The simulator likely converts the dense clutter into many spurious events with imprecise timestamps, which reach the attention model and compete with the objects. On recorded data, instead, the filter removes most isolated events, so that the objects remain the most salient structures in the scene. On the monitor recordings with the DAVIS camera, attention settled on an object in most steps, although not always on the instructed one (68.8\% compliance against 81.6\% lock rate). The filter likely contributes to this robustness. By retaining only events supported by a neighboring pixel within 500~\textmu s, it favours the dense contours of objects over the thin, sparse strokes of the clutter, and may thus act as a first separation between objects and noise before saliency is computed.

\textit{Effect of keyword spotting:} When the commands were predicted by the keyword spotter from \textit{SpeechEnergy} recordings, compliance without clutter decreased from 100\% to 80\% on IEBCS and from 98.4\% to 83.6\% on DAVIS, while the lock rate remained almost unchanged (99.2\% and 98.4\%). Attention therefore still settled on an object in almost every step, but more often on a wrong one. This pattern points to errors in the commands rather than in the saliency map. A misclassified keyword sends the fovea in the wrong direction, while a keyword rejected for low confidence leaves attention on the current object, so that in both cases the step still ends on an object. With clutter, keyword spotting errors added to those of the saliency map, lowering compliance further to 16.4\% on IEBCS and 49.6\% on DAVIS.

\textit{Real-world scenarios:} On real objects, clutter had little effect on the modulation. With written commands, compliance was 99.0\% without clutter and 90.7\% with it (Table~\ref{tab:real}). With two or three objects, every command reached its target (100\% compliance), with or without clutter. Unlike the synthetic clutter, which covers the whole background, the cables form elongated structures that lack the shape of a proto-object. They therefore test whether attention can be distracted by salient but non-object regions, and in most steps it was not. The cables affected compliance only in the 2 $\times$ 2 layout (68.0\% and 76.0\%), where the objects lie closer to the cables. With \textit{SpeechEnergy} commands, compliance was 74.7\% without clutter and 64.3\% with it, close to the synthetic results. This confirms that, in real scenes as well, the remaining errors come mainly from keyword spotting rather than from the modulation. More complex and cluttered real-world scenes have already been addressed in previous work~\cite{d2022event,iacono2019proto}. Here, the real-world evaluation was therefore limited to controlled scenes, since the focus of this work is on the top-down modulation rather than on the bottom-up saliency itself. For real-world scenes we also evaluate keywords spoken live into a Krux Pin microphone, reaching 80.3\% compliance without clutter and 76.3\% with it. This shows that KWS-GNN generalizes to real use. Compliance is even higher than with \textit{SpeechEnergy}, as live words are spoken clearly, while GSCDv2 contains empty or noisy samples.

\section{Conclusion}
\label{sec:conclusion}
This work introduced, to our knowledge for the first time, a fully bio-inspired architecture in which spoken directional keywords modulate a spiking proto-object attention model, adding top-down, task-driven control to bottom-up visual attention. Keywords are recognized from the events of a neuromorphic auditory sensor by a graph neural network on an FPGA, with an end-to-end latency of 62~\textmu s and an estimated power of 0.483~W. The network  is trained on \textit{SpeechEnergy}, a voice-range spiking dataset that reduces the event rate by 77\% while improving accuracy. 
The keywords act on the vision saliency map through a modulation grounded in human attention, in which a direction word shifts attention toward the indicated side~\cite{hommel2001symbolic} and the shift ends on an object~\cite{stoll2015overt,nuthmann2010object}, without prior knowledge of object locations. The modulation was evaluated with written and spoken commands on simulated and monitor-recorded events of synthetic scenes and on real objects, with and without clutter. Finally, the demonstrator validates the complete architecture in a real-world setting, with real objects and commands spoken live, reaching 80.3\% compliance without clutter and 76.3\% with it, relying only on visual saliency. As a proof of concept, the system leaves room for future work. Saccade-like jumps could shorten the 0.7~s shift towards the 200~ms of humans~\cite{allopenna1998tracking}, and guiding attention by object names rather than directions will require representing object features.
Finally, deploying the sVA and the modulation on neuromorphic hardware~\cite{dangelo2025wandering} would bring the whole system within the energy constraints of robotic platforms.

\section*{Video, Code and Data availability}

A video of the system and demonstrator is available at \url{https://www.youtube.com/watch?v=M6YN-KH_aRg}.

The code and the data can be found at \url{https://github.com/Neuro-inspired-Perception-and-Cognition/kws_visual_attention}.

\section*{Acknowledgments}
{\footnotesize RR was supported by the ROBOPROX Women's Forum fellowship (EU, CZ.02.01.01/00/22\_008/0004590), GDA and PR by the GA\v{C}R project PIONEER (26-23432S), and PW by the AGH `Excellence initiative -- research university' programme and the Polish National Science Centre (2024/53/N/ST6/04331). This work used the PLGrid infrastructure (ACK Cyfronet AGH, grant PLG/2026/019156).\par}

\printbibliography

\end{document}